\PassOptionsToPackage{preprint}{icml2026}
\pdfoutput=1
\PassOptionsToPackage{preprint}{icml2026}
\documentclass{article}

\usepackage{microtype}
\usepackage{graphicx}
\usepackage{subcaption}
\usepackage{booktabs}
\usepackage{hyperref}

\usepackage{icml2026}

\usepackage{amsmath}
\usepackage{amssymb}
\usepackage{mathtools}
\usepackage{amsthm}
\usepackage{xspace}
\usepackage{pifont}
\usepackage{fontawesome5}%
\usepackage{tikz}
\usetikzlibrary{arrows.meta}
\usetikzlibrary{tikzmark,calc}%
\definecolor{ourstint}{HTML}{E4F2EF}%
\usepackage[capitalize,noabbrev]{cleveref}

\newcommand{\method}{\textbf{\textsc{Coding-WAM}}\xspace}
\newcommand{\kit}{\textsc{ImagineKit}\xspace}
\definecolor{cwacode}{HTML}{238A7D}\definecolor{cwaworld}{HTML}{C2502F}\definecolor{cwaaction}{HTML}{B8811A}
\newcommand{\ctwa}{\mbox{{\color{cwacode}Code}2{\color{cwaworld}World}2{\color{cwaaction}Action}}\xspace}

\newcommand{\sensor}{S}
\newcommand{\twin}{\mathcal{T}}
\newcommand{\prog}{P}
\newcommand{\rollout}{\xi}
\newcommand{\refv}{r}
\DeclareMathOperator{\Enc}{Enc}

\icmltitlerunning{Code2World2Action: Code-Guided World Action Models}

\begin{document}

\newcommand{\paperabstract}{%
World action models (WAMs) control robots by predicting a video of how a manipulation task will unfold and acting
on this prediction. To generate this video, the model must infer a feasible sequence of robot motions from a
language instruction. Errors in the predicted motion can then propagate to the robot's actions. Recent methods
guide the prediction with a human video of the task, but the WAM must still adapt the shown motion to the robot's
embodiment and current scene. We instead follow a \ctwa pipeline, in which a coding agent solves the
task in code and in a simulated world before the robot acts. This brings test-time reasoning and physics-based
verification to the WAM. Our method, \method, builds a physics twin of the current scene from a
single RGB-D image. The agent translates the instruction into a program and revises it in the twin until the
simulated robot completes the task. We render the successful rollout from the robot's viewpoint as a
\emph{twin video}, which the WAM follows in closed loop using live observations. The twin video thus carries a plan tested in code to the WAM's learned control, so the same
policy handles unseen tasks and layouts without new human videos. Across
seven unseen RoboTwin~2.0 tasks, the same WAM achieves a mean success rate of 61.6\% with twin videos and 54.6\%
with human videos when fine-tuned on the same robot episodes.
On a real robot, \method places a previously unseen can at the specified target in 24 of 30 trials across novel
layouts.}
\newcommand{\teasercaption}{\textbf{A coding agent writes the reference for a world action model.} Prior work
  gives the model a human video (top), which shows a human hand in another scene and a motion untested on the robot.
  \method gives it a \emph{twin video} (bottom), in which a coding agent has programmed the robot's own motion and
  verified it in a simulation of the current scene. The model follows the twin video in closed loop (middle).
  \textbf{Right.} Average success rate on seven unseen RoboTwin~2.0 tasks. Zero-WAM$^{\dagger}$ and \method are
  fine-tuned on the same robot episodes and differ only in the reference. The other numbers are those reported by
  Zero-WAM.}

\ifdefined\ispreprint
  \definecolor{fpaccent}{HTML}{C2502F}
\definecolor{fptint}{HTML}{FBF2EC}
\definecolor{fpamber}{HTML}{B8811A}%
\definecolor{fpteal}{HTML}{238A7D}%

\newcommand{\fpsup}[1]{\textsuperscript{\normalfont #1}}%
\newif\iffpshowauthors \fpshowauthorstrue
\newcommand{\fpauthors}{Wenrui Bao\fpsup{1}, Xinxin Liu\fpsup{1}, Bin Ren\fpsup{2}, Yunhao Ge\fpsup{3}, Yuzhang Shang\fpsup{1}}
\newcommand{\fpaffiliations}{\fpsup{1}University of Central Florida\qquad \fpsup{2}EPFL\qquad \fpsup{3}Dream Labs}
\newcommand{\fplogo}[2]{\raisebox{\dimexpr 17pt-0.5\dimexpr#1\relax\relax}{\includegraphics[height=#1]{#2}}}
\newcommand{\fplogos}{\fplogo{32pt}{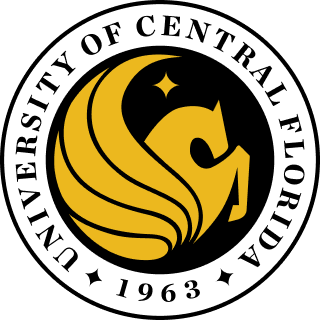}\hspace{12pt}\fplogo{13pt}{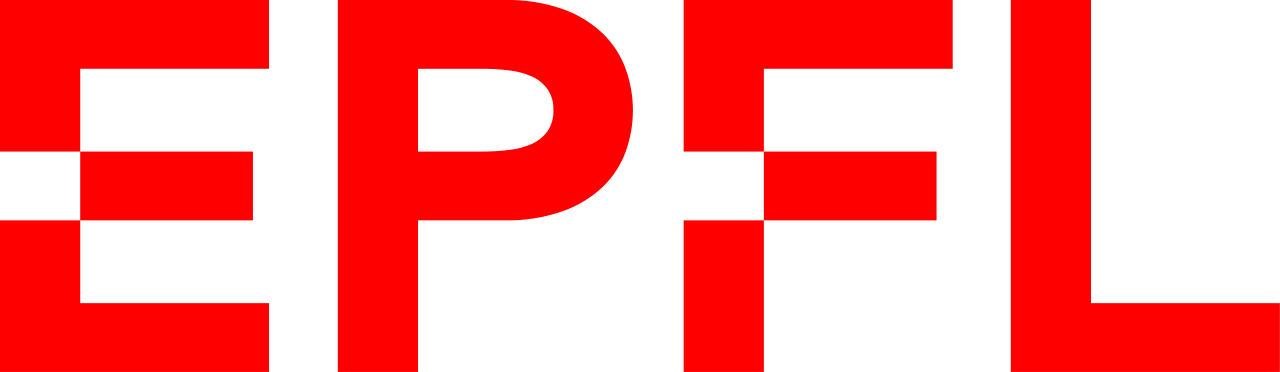}\hspace{12pt}\fplogo{9pt}{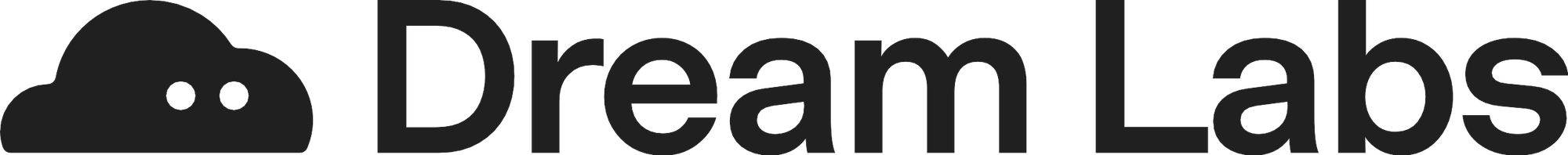}}
\newcommand{\fpprojectpage}{\href{https://bwr-hhh.github.io/Coding-WAM/}{\mbox{https://bwr-hhh.github.io/Coding-WAM}}}
\newcommand{\fpcoderepo}{\href{https://github.com/BWR-hhh/Coding-WAM}{\mbox{https://github.com/BWR-hhh/Coding-WAM}}}
\newcommand{\fpcontact}{\href{mailto:wenrui.bao@ucf.edu}{\mbox{wenrui.bao@ucf.edu}}}%

\newcommand{\fplinkrow}[3]{\makebox[1.5em][l]{\small\color{fpaccent}#1}\makebox[\fplabelwidth][l]{\fpsans\bfseries\small #2}{\small #3}}
\newcommand{\fpsans}{\sffamily}%
\newcommand{\fptitlefont}{\fontfamily{qpl}}%
\newcommand{\fpurlfont}{\fontfamily{zi4}\selectfont}%
\newlength{\fplabelwidth}%
\newlength{\fpteaserwidth}\setlength{\fpteaserwidth}{\textwidth}%
\newlength{\fpfill}\setlength{\fpfill}{0pt}%
\newlength{\fpreserve}\setlength{\fpreserve}{36pt}
\newcommand{\preprintfrontblock}{%
  \thispagestyle{plain}%
  \hypersetup{pdftitle={Code2World2Action: Code-Guided World Action Models}}%
  {\color{fpaccent}\hrule height 0.5pt}
  \vskip\dimexpr 0.17in+\fpfill\relax
  {\centering\fptitlefont\bfseries\fontsize{18}{22.5}\selectfont
    {\color{fpteal}Code}2{\color{fpaccent}World}2{\color{fpamber}Action}:\\ Code-Guided World Action Models\par}
  \vskip\dimexpr 0.15in+\fpfill\relax
  {\color{fpaccent}\hrule height 0.5pt}
  \iffpshowauthors
  \vskip\dimexpr 0.19in+\fpfill\relax
  {\centering\fpsans\bfseries\fontsize{11.5}{15}\selectfont \fpauthors\par}
  \vskip\dimexpr 0.11in+\fpfill\relax
  {\centering\fpsans\fontsize{9.5}{12}\selectfont \fpaffiliations\par}
  \fi
  \vskip\dimexpr 0.19in+1.5\fpfill\relax
  \noindent\begin{tikzpicture}
    \node[rounded corners=6pt, fill=fptint, draw=fpaccent!45, line width=0.5pt, inner xsep=15pt, inner ysep=9pt,
          outer sep=0pt, text width=\dimexpr\textwidth-30pt-0.5pt\relax, align=justify] {%
      {\centering\fpsans\bfseries\fontsize{12}{14}\selectfont\color{fpaccent}Abstract\par}\vskip 6pt
      \paperabstract\par\vskip 11pt%
      {\hypersetup{urlcolor=fpaccent}%
       \settowidth{\fplabelwidth}{\fpsans\bfseries\small Project page\quad}%
       \fplinkrow{\faGlobe}{Project page}{\fpurlfont\fpprojectpage}\par\vskip 2.5pt
       \fplinkrow{\faGithub}{Repository}{\fpurlfont\fpcoderepo}\par\vskip 2.5pt
       \fplinkrow{\faEnvelope}{Contact}{\fpurlfont\fpcontact}%
       \hfill\smash{\fplogos}}};
  \end{tikzpicture}\par
  \vskip\dimexpr 0.13in+1.5\fpfill\relax
  {\centering
    \includegraphics[width=\fpteaserwidth]{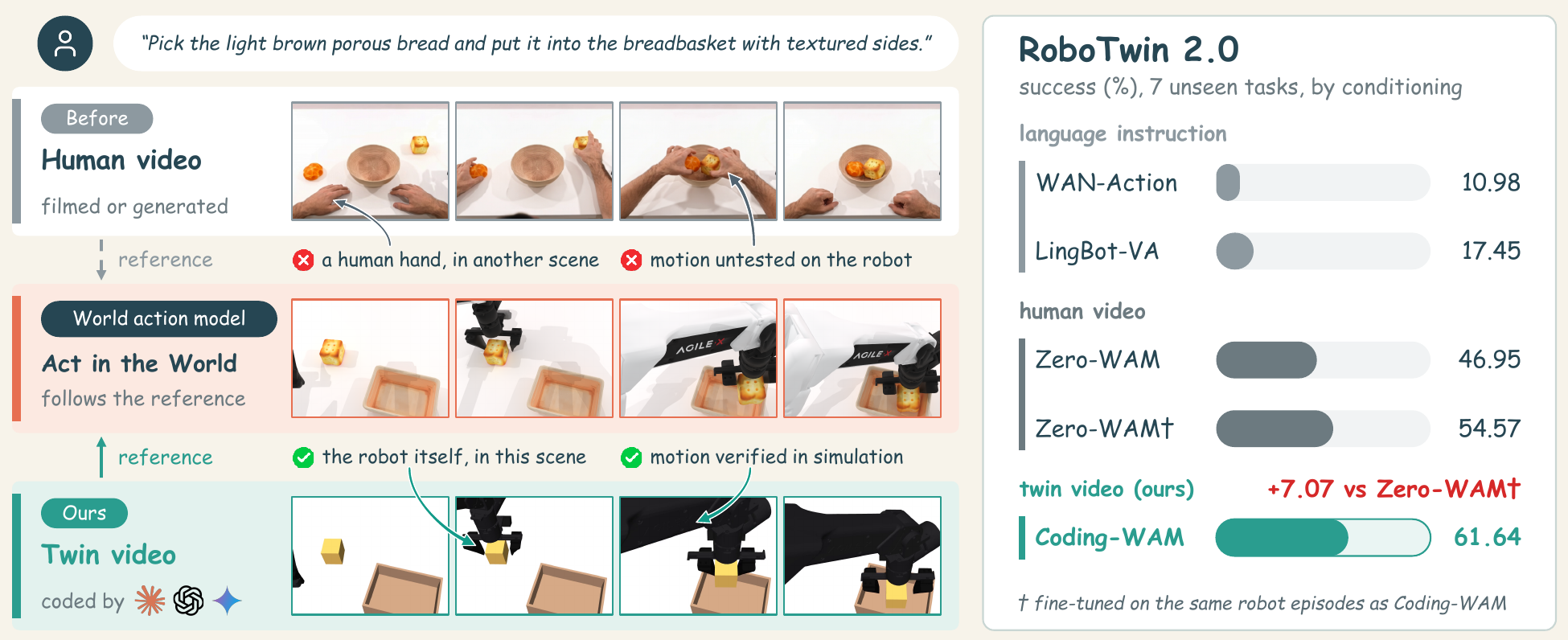}\par
    \captionof{figure}{\teasercaption}\label{fig:teaser}\par}
  \vskip-\fpreserve
}
\begingroup
  \makeatletter\setbox0\vbox{\hsize\textwidth \@parboxrestore \preprintfrontblock}\makeatother
  \dimen0=\dimexpr\ht0+\dp0+\fpreserve-\textheight\relax%
  \ifdim\dimen0>0pt
    \setbox2\hbox{\includegraphics[width=\textwidth]{figures/teaser_ppt.pdf}}%
    \global\fpteaserwidth=\dimexpr\textwidth-\dimen0*\numexpr\textwidth\relax/\numexpr\ht2\relax\relax
    \PackageWarningNoLine{frontpage}{The first page is \the\dimen0\space too tall. The teaser is narrowed to
      \the\fpteaserwidth\space of \the\textwidth. Shorten the abstract or the spacing in frontpage_preprint.tex}%
  \else
    \global\fpfill=\dimexpr-\dimen0/\iffpshowauthors 7\else 5\fi\relax
    \typeout{frontpage: \the\dimexpr-\dimen0\relax\space free on page 1, \the\fpfill\space added per gap}%
  \fi
\endgroup
\setcounter{figure}{0}%
\twocolumn[\preprintfrontblock]
\makeatletter\global\icml@noticeprintedtrue\makeatother

\mbox{}\clearpage

\else
  \twocolumn[
    \icmltitle{Code2World2Action:\\
      Code-Guided World Action Models}

    \begin{icmlauthorlist}
      \icmlauthor{Anonymous Author}{anon}
    \end{icmlauthorlist}
    \icmlaffiliation{anon}{Anonymous Institution}
    \icmlcorrespondingauthor{Anonymous Author}{anon@example.com}
    \icmlkeywords{world action models, in-context imitation, digital twins, coding agents, robot manipulation}
    \vskip 0.3in
  ]

  \printAffiliationsAndNotice{}

  \begin{abstract}
    \paperabstract
  \end{abstract}

  \begin{figure*}[t]
    \centering
    \includegraphics[width=\textwidth]{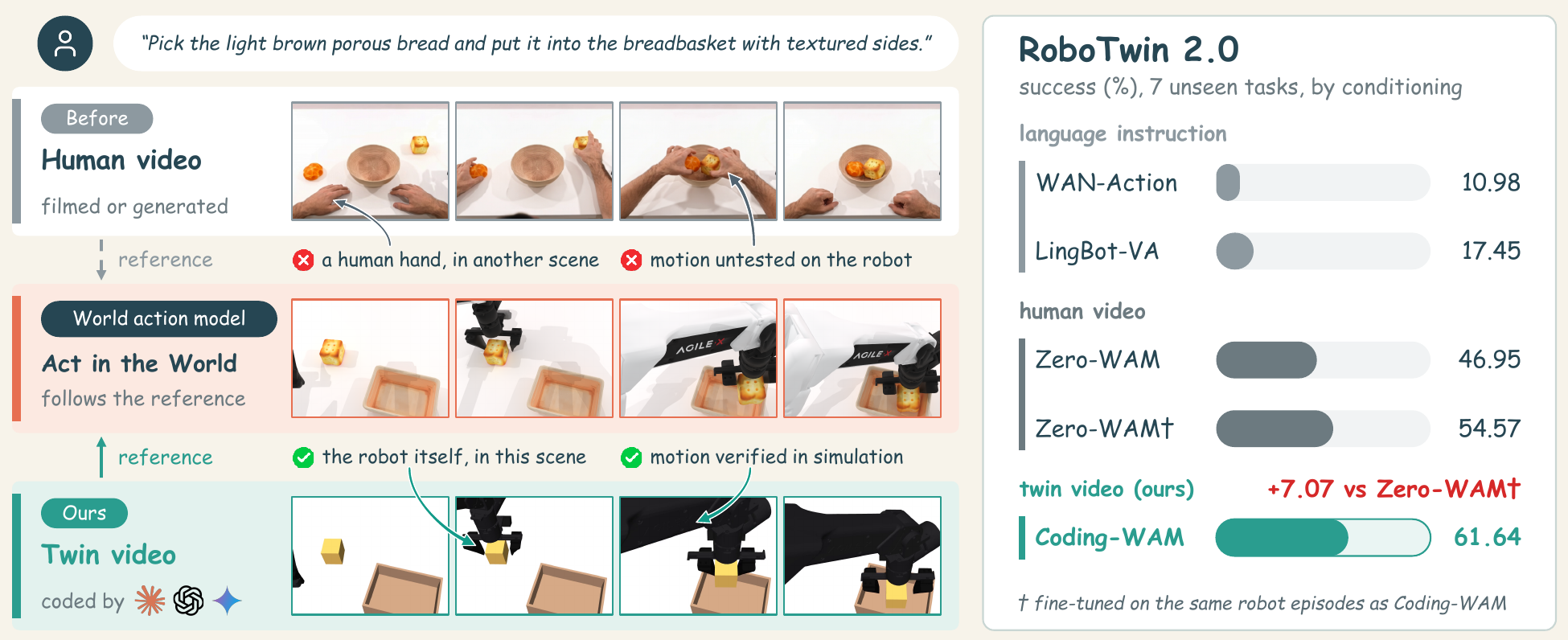}
    \caption{\teasercaption}
    \label{fig:teaser}
   \vspace{-0.2in}
  \end{figure*}
\fi

\section{Introduction}
\label{sec:intro}

World action models (WAMs) are rapidly gaining popularity in robot manipulation~\citep{wamsurvey}, and those built
on large pre-trained video generators have become capable policies~\citep{videopolicy,cosmospolicy,dreamzero}.
However, given only a language instruction, a WAM has to imagine on its own how the task will unfold, and its
actions follow what it imagines. The correctness of this imagined video cannot be guaranteed.
DreamZero~\citep{dreamzero} reports that most of its failures stem from errors in the generated video rather than
from action prediction.

To address this problem, some recent methods provide the model with a demonstration video, which shows how the
task should unfold.
RoboTTT~\citep{robottt} lets a long-context robot policy imitate an unseen task configuration from a single human video placed in its context. Zero-WAM~\citep{zerowam} prepends a
human video of the task to the input of a WAM as an in-context reference, and the WAM follows this reference on
unseen tasks. Despite this progress, a human video has two limitations as a reference. First, the WAM must still map the person's hand motion to the robot's gripper and adapt it to the current
object positions and camera view. Second, the video alone cannot establish whether the robot can perform the
resulting motion.
Both limitations arise because a human video is not made for the robot or for the scene in which the robot has to
act.

\emph{Can we give a WAM a reference that shows the robot itself performing the task in its current scene?} Our idea is to produce this reference at test time by first solving the task in simulation. We let a coding agent imagine the
task in code and generate a simulated video of the task, which we call a \emph{twin video} (\cref{fig:teaser}, bottom). Because a program can be executed, tested and revised, expressing the task as
code lets the agent specify both a candidate plan and a test of its outcome. For example, the agent can program a
grasp and a placement, and then check whether the bread comes to rest in the basket after release. If the check
fails, the agent revises the program before the robot moves. 

Such a twin video overcomes both limitations of a
human video. First, it is made for the robot and for this one task. The agent's program moves the robot's own model
among the objects of the current scene, and the video shows the motion as the robot will see it. The WAM then only
has to follow the motion that the twin video shows, and no longer has to learn how a human's motion in another
scene carries over to its own robot and scene. Second, the twin video that the WAM receives shows a solution that
has already succeeded in a simulation of the current scene. If the basket moves to the other side of the bread, the
agent generates a new twin video while the WAM stays unchanged. The same WAM can thus handle new tasks and layouts
without a human video for each of them.

Building on this idea, we propose \method, which follows a \ctwa pipeline from code to a simulated world to action in
two stages (\cref{fig:overview}). In the first stage, \emph{imagine in code}, perception turns one RGB-D image of the scene into a
physics twin of simple primitives. The agent writes and revises its program in this twin until the
robot's motion is verified to complete the task. Rendered from the pose of the robot's camera, this verified motion
becomes the twin video. In the
second stage, \emph{act in the world}, a WAM follows the twin video in closed loop. The WAM observes the real scene at every step, so its actions follow the twin
video while responding to the scene as it actually is. In this division of work, the agent reasons in code, where a plan can be tested before it is used, and the WAM acts
through learned visuomotor control. The twin video is therefore more than a new kind of reference. It is the bridge
between the two, and it turns the agent's tested plan into the kind of input a WAM is built to follow.

We validate \method through experiments in simulation and on a real robot arm. On seven unseen RoboTwin~2.0
tasks~\citep{robotwin2}, replacing the human video with a twin video lifts the average success rate of Zero-WAM from
54.6\% to 61.6\%. Both models are fine-tuned on the same robot episodes and differ only in their reference videos.
Beyond the higher success rate, the WAM
also learns to rely on a twin video far more than on a human video. When we exchange the reference for one from
another task, the action loss rises by 18\% for the WAM fine-tuned on twin videos, but by only 1.5\% for the WAM
fine-tuned on human videos.
Finally, on a real robot arm, \method generalizes zero-shot to an unseen object in new layouts, bringing a can that
appears in no demonstration to the instructed bowl, plate or basket in 24 of 30 trials.

Our contributions are as follows.
\begin{itemize}
  \item We introduce the \emph{twin video}, a simulated video of the robot itself performing the task in its current
  scene, as a new kind of reference for WAMs. Unlike a human video, it shows a motion that a coding agent has
  programmed and verified in simulation.
  \item We propose \method, a \ctwa pipeline that uses the twin video as a bridge between a coding agent's reasoning in code and a
  WAM's learned visuomotor control. Through this bridge, the WAM gains test-time reasoning and physics-based
  verification while still acting in closed loop.
  \item We show in simulation and on a real robot arm that a twin video is a better reference than a human video. It
  lifts the average success rate on seven unseen RoboTwin~2.0 tasks from 54.6\% to 61.6\%, and \method generalizes
  zero-shot to an unseen object in new layouts on the real robot.
\end{itemize}

\section{Related Work}
\label{sec:related}

\paragraph{World action models.}
World action models (WAMs; surveyed by \citealt{wamsurvey}) extend diffusion policies~\citep{diffusionpolicy} and
vision-language-action models~\citep{rt2,openvla,pi0,pi05} with video prediction. They recover actions from a
generated video~\citep{unipi}, build policies on video prediction~\citep{gr1,gr2,vpp}, model video and action
jointly~\citep{uva,uwm}, or adapt large pre-trained video generators~\citep{videopolicy,mimicvideo,cosmospolicy,dreamzero,fastwam}.
In all of them the prediction of how the task will unfold is the model's own, and its errors can carry over to the
action~\citep{dreamzero}. Some vision-language-action models add a reasoning step before they act, in which a learned
model generates a subgoal image~\citep{cotvla,pi07}, subgoal text and images~\citep{anticipationvla} or continuous
thoughts~\citep{contreason}. This reasoning is a learned prediction and is not tested in a physics simulation.
In contrast, \method keeps a WAM as the executor but takes the plan from a coding agent,
which verifies it in a physics simulation of the current scene.
\vspace{-0.1in}

\paragraph{Demonstration videos and generated video plans.}
A task can be specified by a demonstration video~\citep{bcz,vid2robot,xskill,uniskill,demoprior}
or by robot trajectories given in context~\citep{icrt}.
Zero-WAM~\citep{zerowam} brings this to WAMs by prepending a human video to a causal video-action model, and the
robot follows it on unseen tasks. Entangle~\citep{entangle} trains on human-robot pairs obtained by video-to-video
generation, CueBridge-WAM~\citep{cuebridge} trains on contexts derived from the robot episodes themselves, and other
work varies the pre-training or how the demonstration enters the model~\citep{watch,wamttt,robottt,cappro}. All of
these methods need a reference for each new task, recorded by a person or produced by image-editing and video
generation models. A related line of work lets a video model generate the plan itself, which is then converted to
actions by inverse dynamics~\citep{unipi,veoact}, by tracking or retargeting~\citep{avdc,dreamitate,dream2flow,lvp}
or by a conditioned policy~\citep{vlp,gen2act}. Nothing guarantees that such a sampled video can be carried out.
Veo-Act~\citep{veoact} attributes 21 of 28 analyzed failures to the generated video, and
Dream2Flow~\citep{dream2flow} counts 12 video-generation failures in 60 real trials. By contrast, \method needs
neither a person nor a video generation model. Its reference shows the same scene, robot and camera view as the
episode it guides, and its motion has passed coded success checks in a rigid-body simulation.

\paragraph{Programs and agent-built twins.}
Language models can write robot behavior as code or constraints that act on the real scene
directly~\citep{codeaspolicies,voxposer,rekep,caap}. Other systems first build a simulation of the scene and search
for the plan there~\citep{simpact,coenv,dworld,agenticrsr,reset}. The robot then executes this plan, so errors in the
twin can carry over to the action. Simulation is also used to produce training data, with scenes and tasks written
by language models~\citep{gensim,gensim2,robogen,robotwin2}, reconstructed from real data~\citep{acdc,r2r2r,phantom},
or programmed by coding agents~\citep{orcas}. DemoFoundry~\citep{demofoundry} is the closest to our imagination
stage, since its coding agents also write control programs that are checked in a physics simulator, but its
rollouts become training demonstrations and are absent at test time. A third group passes simulated or rendered
content to a model at inference, as extra views or candidate trajectories for a multimodal
model~\citep{spatialharness,antigrounding}, as guidance for image and video
generators~\citep{gpt4motion,bwmforge}, or as a condition for a video predictor~\citep{vptwin}.
SimForcing~\citep{simforcing} trains a world model with a simulation condition that the model predicts itself at
inference, and some systems couple an agent or generated code with the future a WAM
imagines~\citep{wasd,agenticwam}. In \method the simulated content is a complete rollout of the task, verified by a
coding agent in a twin of the current scene. It is neither executed directly nor used as training data for the test
task. It is rendered and given to the WAM as its in-context reference, so the agent decides what should happen and
the WAM carries it out in closed loop.

\section{Method}
\label{sec:method}

\begin{figure*}[t]
  \centering
  \includegraphics[width=\textwidth]{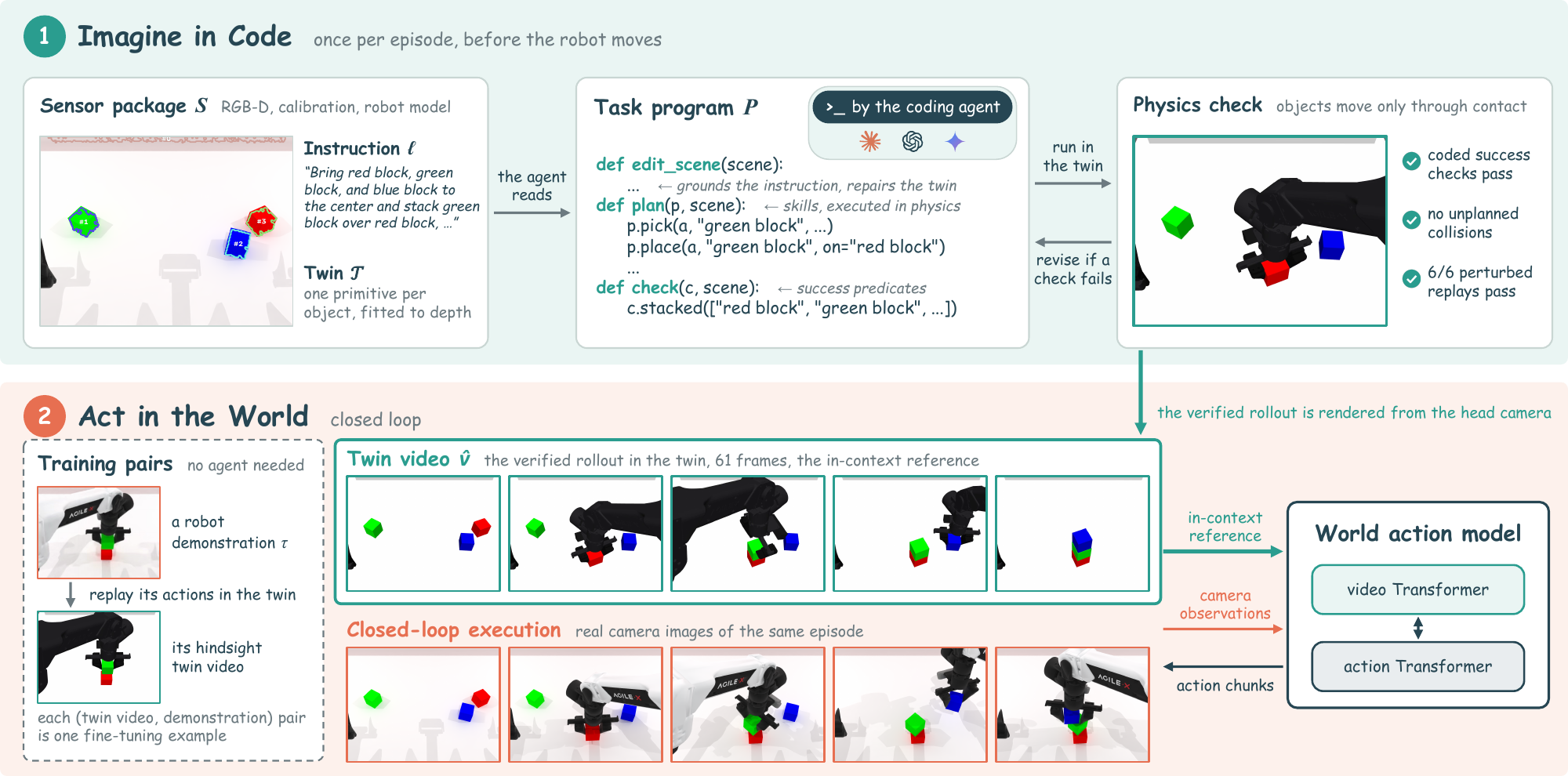}%
  \caption{\textbf{Overview of \method}, shown on one evaluation episode (stacking three blocks). \textbf{(1)
  Imagine.} From the robot's own sensor package, perception builds a twin of primitives; a coding agent writes a
  task program (abridged, gray notes are ours), which is executed in physics and accepted only when its coded checks pass, also under
  perturbed replays. The accepted rollout is rendered from the pose of the robot's head camera. \textbf{(2) Act.}
  The twin video replaces the human demonstration video as the in-context reference of a world action model, which
  executes the task in closed loop. \textbf{Training pairs} come from replaying demonstrations in their own twins,
  without an agent. Green frames are twin renders and orange frames are robot camera images.}
  \label{fig:overview}
  \vspace{-0.2in}
\end{figure*}

\method has two stages (\cref{fig:overview}). Before the robot moves, a coding agent produces a twin video of the
task in the current scene (\cref{sec:imagine}). A world action model then follows this video in closed loop
(\cref{sec:act}). We first state the setting and the model we build on (\cref{sec:overview}).

\subsection{Problem Setting and Preliminaries}
\label{sec:overview}

We consider language-specified robot manipulation. An episode gives the robot an instruction $\ell$ and, before
it moves, a \emph{sensor package}
\begin{equation}
  \sensor = \big(I^{\text{head}}, D^{\text{head}}, K, T_{wc},\, \{I^{\text{wrist}}_j\},\, q_0,\, \mathcal{M}\big),
\end{equation}
which holds one RGB-D image from the head camera with its intrinsics $K$ and extrinsic calibration $T_{wc}$ to the
robot base frame, the wrist RGB images, the joint state $q_0$, and the robot model $\mathcal{M}$ (kinematics and
collision geometry). The robot must then complete the task in closed loop. At every step $t$ a policy $\pi$ maps the
camera observations received so far to the next action,
\begin{equation}
  a_t \sim \pi\big(\,\cdot \mid o_{\le t},\ \ell,\ \sensor\big).
  \label{eq:policy}
\end{equation}

\paragraph{In-context world action models.}
\label{sec:prelim}
We build on Zero-WAM~\citep{zerowam}, a causal video-action model converted from the Wan2.2-TI2V-5B video diffusion
transformer~\citep{wan}. A robot trajectory is split into chunks $\{(x^i, a^i)\}_{i=1}^{N}$, where $x^i$ is a chunk
of VAE latents of the multi-view robot video and $a^i$ is the temporally aligned action chunk. Given a reference
video $\refv$ that shows the task being done, the model predicts the next video chunk and then decodes the next
action chunk from it,
\begin{equation}
\begin{aligned}
  p_\theta\big(x^{i+1}, a^{i+1} &\mid x^{\le i}, a^{\le i}, \refv\big)
  = p^{\text{vid}}_\theta\big(x^{i+1} \mid x^{\le i}, a^{\le i}, \refv\big)\\
  &\cdot\, p^{\text{act}}_\theta\big(a^{i+1} \mid x^{\le i}, a^{\le i}, x^{i+1}\big).
\end{aligned}
\label{eq:factor}
\end{equation}
The two factors are a video stream and an action stream with separate parameters that share the attention layers
of one token sequence, and both are trained with flow matching~\citep{flowmatching}. The reference is encoded by the
same VAE and prepended to the sequence as clean prefix tokens. Only the video stream attends to it. The action
stream decodes actions from the robot's own history and the predicted next video chunk, so the reference
influences actions only through the robot video that the model predicts for the current scene. In Zero-WAM the
reference is a human demonstration video of the task.

\subsection{Imagine in Code: A Coding Agent Produces the Twin Video}
\label{sec:imagine}

Given a new task and scene, a coding agent produces the twin video. The agent is a general-purpose LLM coding agent,
and we give it pre-written code to make this fast. This toolkit, \kit, consists of perception that builds the twin,
a library of skills and checks that run inside it, and a runner that reports results to the agent. With this code
the agent only has to write a short task program. \Cref{alg:imagine} summarizes the loop, and Appendix~\ref{app:imagine}
gives the details.

\paragraph{Twin construction.}
Perception uses the head RGB-D image only. The depth pixels are back-projected to the robot base frame, the table
plane and the robot are removed, and each remaining segment is fitted with one primitive (a box, a cylinder, a bowl
or a plate). The twin $\twin$ is a MuJoCo model~\citep{mujoco} of the robot, the table, these primitives, and
virtual cameras at the calibrated poses of the real ones. The agent reads the head image with every object outlined
and numbered, together with a text list of the objects. No object detector, mesh database or pose estimator is
involved, so the twin is a coarse copy of the scene.

\paragraph{The task program.}
The agent writes a program $\prog = (\textsc{edit}, \textsc{plan}, \textsc{check})$ of three functions, usually 10
to 40 lines in total. \textsc{edit} grounds the instruction and repairs the twin. It selects the objects that
$\ell$ refers to by their properties, and it corrects perception where the annotated image disagrees with the
fitted primitives, for example by merging segments or by adding a handle or a hinged door. \textsc{plan} is a
sequence of skill calls such as \texttt{pick}, \texttt{place} and \texttt{press}. Each skill solves inverse
kinematics, rejects candidates whose motion would collide, and then executes the chosen waypoints in physics.
Objects are never attached to the gripper, so a grasp that would slip or a placement that would topple does so in
the twin. \textsc{check} states the success predicates on the final twin state, for example that one object rests
inside another or that a joint has moved. The checks must express what the instruction asks, and the agent may not
loosen them to pass.
\paragraph{Verification in physics.}
The runner executes the program and returns the outcome of every check with its measured value, together with the
first error of any skill that failed. It then replays the plan $K=6$ times with every movable object displaced by a
small random offset and rotation, which tests whether the plan survives perception errors of that size. The agent
revises the program until the nominal run passes all checks and most replays succeed, within a budget of $B$ runs.
Throughout, the agent sees only the sensor package, the pre-written code with its documentation, and the runner's
output. It has no access to the real environment's state or success signal.

\begin{algorithm}[!t]
  \caption{Imagination for one episode}
  \label{alg:imagine}
  \begin{algorithmic}[1]
    \STATE {\bfseries Input:} sensor package $\sensor$, instruction $\ell$, run budget $B$, replays $K$
    \STATE $\twin \leftarrow \textsc{Perceive}(\sensor)$ \hfill $\triangleright$ primitives from one RGB-D view
    \STATE agent reads the annotated image and object list
    \FOR{$b = 1$ {\bfseries to} $B$}
      \STATE agent writes or revises $\prog = (\textsc{edit}, \textsc{plan}, \textsc{check})$
      \STATE $\twin' \leftarrow \textsc{edit}(\twin)$
      \STATE $\rollout \leftarrow \textsc{Simulate}(\twin', \textsc{plan})$ \hfill $\triangleright$ skills run in physics
      \STATE $s \leftarrow \textsc{check}(\rollout)$ \hfill $\triangleright$ coded success predicates
      \STATE $s_k \leftarrow \textsc{check}\big(\textsc{Simulate}(\twin'\!\oplus\delta_k, \textsc{plan})\big)$, $k=1..K$ \hfill $\triangleright$ perturbed replays
      \STATE runner returns $s$, $\{s_k\}$, per-check values and the skill log
      \IF{$s$ and most $s_k$ hold}
        \STATE {\bfseries break}
      \ENDIF
    \ENDFOR
    \STATE $\hat{v} \leftarrow \textsc{Render}(\rollout;\ \text{head camera at } T_{wc})$
    \STATE {\bfseries Output:} twin video $\hat{v}$
  \end{algorithmic}
\end{algorithm}

\paragraph{Rendering the reference.}
The accepted rollout $\rollout$ is rendered from the virtual head camera, which sits at the calibrated pose of the
real one. The first frame of $\hat{v}$ therefore lines up with the robot's first real observation, and every later
frame shows where the gripper and the objects should be in the robot's own image coordinates. We resample $\hat{v}$
uniformly to $T_r = 61$ frames and encode it with the WAM's VAE to obtain the reference $\refv = \Enc(\hat{v})$.
Uniform resampling removes the plan's absolute duration, so the reference conveys the order and relative timing of
the phases, not a speed to match.

\subsection{Act in the World: Following the Twin Video}
\label{sec:act}

\begin{table*}[t]
\caption{Success rates (\%) on the seven unseen tasks of RoboTwin~2.0. The first three columns are the numbers
reported by Zero-WAM, as the mean and standard deviation over three evaluation seeds of 100 rollouts each.
WAN-Action and LingBot-VA are language-conditioned, whereas Zero-WAM is conditioned on a human video. The last two
columns are fine-tuned on the same robot episodes, Zero-WAM$^{\dagger}$ with human reference videos and \method
with twin videos. They report the mean over 200 episodes per task (20 scene seeds, 10 episodes each) and its
standard error over seeds. Their averages combine the per-task standard errors as for independent tasks.}
\label{tab:robotwin}
\centering
{\setlength{\tabcolsep}{5.2pt}%
\begin{tikzpicture}[remember picture,overlay]
  \fill[ourstint,rounded corners=5pt] let \p1=(pic cs:oursA), \p2=(pic cs:oursB), \p3=(pic cs:oursC) in
    (\x1-4.7pt,\y1+10.5pt) rectangle (\x2+4.7pt,\y3-5.5pt);
\end{tikzpicture}%
\begin{tabular*}{\textwidth}{@{\extracolsep{\fill}}lccccc@{\hspace{\tabcolsep}}}
\toprule
Task & \shortstack{WAN-Action\\\citep{zerowam}} & \shortstack{LingBot-VA\\\citep{lingbotva}} &
\shortstack{Zero-WAM\\\citep{zerowam}} & \shortstack{Zero-WAM$^{\dagger}$\\(human video)} & \shortstack{\tikzmark{oursA}\method\tikzmark{oursB}\\(twin video)} \\
\midrule
Place object on scale  & $3.00 \pm 2.16$  & $6.17 \pm 4.87$   & $24.67 \pm 2.05$ & $39.00 \pm 7.14$ & $\mathbf{59.00} \pm 3.83$ \\
Stamp seal             & $7.33 \pm 1.25$  & $3.67 \pm 2.49$   & $47.00 \pm 4.55$ & $70.50 \pm 4.32$ & $\mathbf{82.50} \pm 3.69$ \\
Open microwave         & $2.26 \pm 1.60$  & $29.33 \pm 10.66$ & $59.00 \pm 2.83$ & $37.50 \pm 4.58$ & $\mathbf{50.50} \pm 4.26$ \\
Move stapler to pad    & $10.67 \pm 1.70$ & $23.33 \pm 8.22$  & $69.14 \pm 2.93$ & $85.50 \pm 3.12$ & $\mathbf{91.50} \pm 2.64$ \\
Place bread in basket  & $15.26 \pm 2.55$ & $17.33 \pm 6.18$  & $35.00 \pm 3.74$ & $47.50 \pm 6.32$ & $\mathbf{54.00} \pm 5.10$ \\
Place empty cup        & $38.33 \pm 2.05$ & $42.33 \pm 7.85$  & $84.87 \pm 0.18$ & $\mathbf{92.50} \pm 3.15$ & $84.50 \pm 3.87$ \\
Stack blocks three     & $0.00 \pm 0.00$  & $0.00 \pm 0.00$   & $9.00 \pm 2.16$  & $9.50 \pm 2.35$ & $9.50 \pm 2.66$ \\
\midrule
Average                & $10.98 \pm 1.07$ & $17.45 \pm 1.40$  & $46.95 \pm 0.72$ & $54.57 \pm 1.78$ & $\mathbf{61.64} \pm 1.44$\tikzmark{oursC} \\
\bottomrule
\end{tabular*}}
\vspace{-0.2in}
\end{table*}

\paragraph{Closed-loop execution.}
At test time the twin video of the episode replaces the human demonstration video. In terms of
\cref{eq:policy}, the policy becomes
\begin{equation}
  \hat{v} = \textsc{Imagine}(\sensor, \ell), \qquad
  a_t \sim \pi_\theta\big(\,\cdot \mid o_{\le t},\ \hat{v}\big),
  \label{eq:ours}
\end{equation}
so the instruction and the sensor package reach the WAM $\pi_\theta$ only through the twin video. The reference
$\refv$ is encoded once and cached. At each step the WAM predicts the
next robot video chunk from the real observation history and the reference, decodes the aligned action chunk,
executes it, and appends the new real observation to the history. We strengthen the reference with classifier-free
guidance~\citep{cfg} on the video stream,
\begin{equation}
  \tilde{u} = u_\theta(\cdot \mid \varnothing) + w\,\big(u_\theta(\cdot \mid \refv) - u_\theta(\cdot \mid \varnothing)\big),
\end{equation}
where $u_\theta$ is the predicted video velocity, $\varnothing$ drops the reference, and $w = 5$. Language is
disabled, so the twin video is the only task specification the model can use.

\paragraph{Training with hindsight twin videos.}
\label{sec:pairs}
A pre-trained in-context WAM has only seen human reference videos. To follow twin videos it is fine-tuned on pairs
$(\refv, \tau)$ of a twin reference and a robot episode $\tau$. In such a pair the reference video must be aligned
with the actions of $\tau$, so it has to show the motion that these actions produce. A plan written by an agent
does not guarantee this, because it may solve the task with another arm, another grasp or another order than the
demonstration. We therefore generate the training reference from the demonstration's own actions. The recorded
robot motion of $\tau$ is replayed in the twin of its scene and rendered from the head camera. We call the result a
\emph{hindsight twin video}, after the hindsight trajectory sketches of RT-Trajectory~\citep{rttrajectory}. It needs
neither a recorded human video nor a video generation model.

We fine-tune the pre-trained Zero-WAM checkpoint on these pairs with its video and action flow-matching losses.
Language is disabled, as at test time. \Cref{sec:experiments} gives the fine-tuning settings.

The training references are replays of demonstrations, while the test references are agent plans, which are
typically shorter and may choose a different grasp or order. Two properties of the interface limit the effect of
this gap. The reference is resampled to a fixed number of frames, so differences in speed vanish. The action stream
also never attends to the reference, so the model cannot copy reference motion into actions and has to realize the
referenced outcome through a predicted video of its own scene.

\section{Experiments}
\label{sec:experiments}

The experiments ask two questions. Can a twin video written by a coding agent replace the human demonstration
video of an in-context WAM (\cref{sec:exp-robotwin})? And what does the fine-tuned model take from its reference
(\cref{sec:exp-analysis})? \Cref{sec:exp-real} reports a test on a real arm.

\begin{figure*}[t]
\centering
\includegraphics[width=\textwidth]{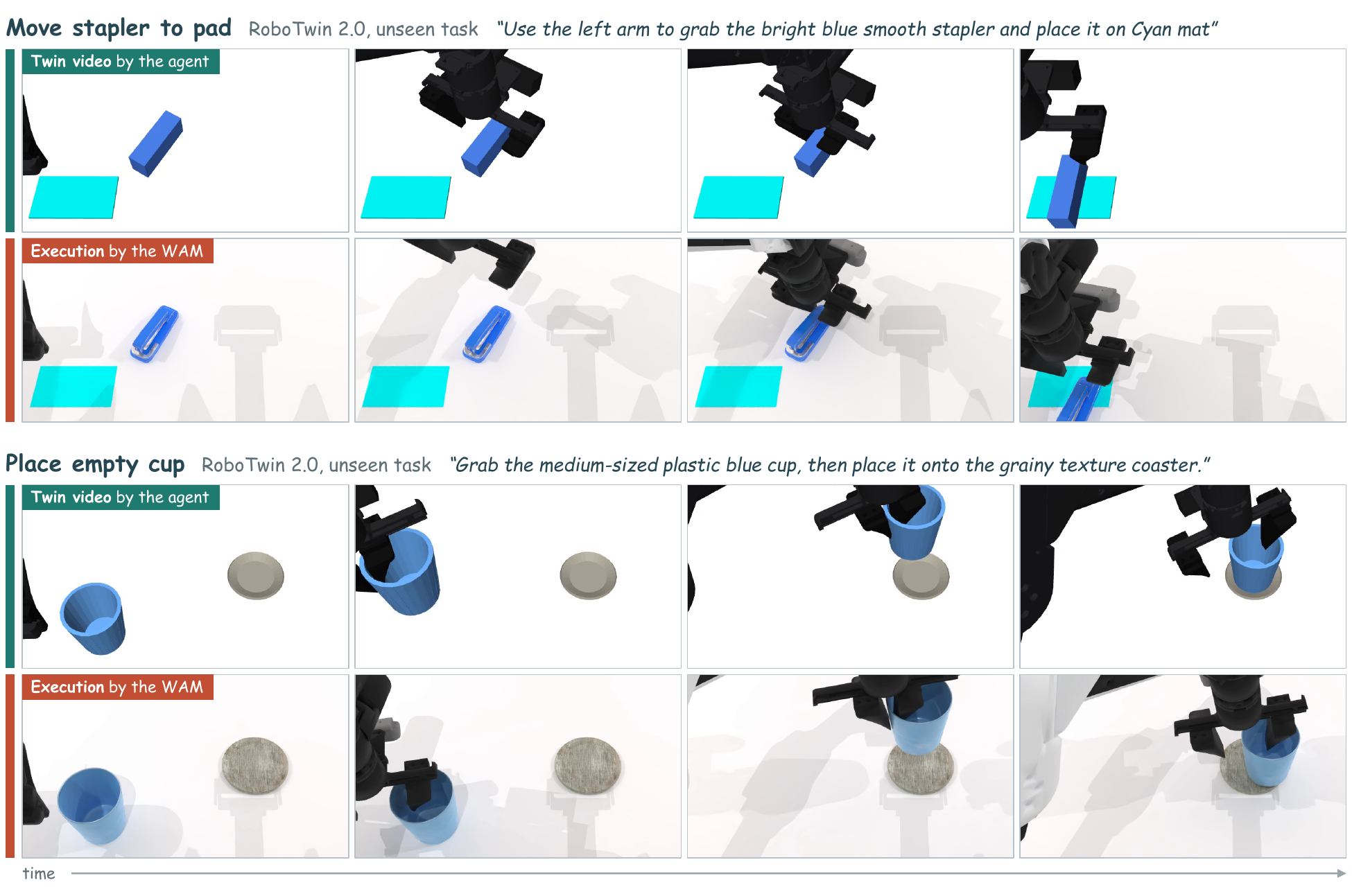}
\caption{Twin videos (upper row of each pair) and the closed-loop rollouts they guide (lower row) on two unseen
RoboTwin tasks, with four stages of each episode from left to right. Frames are matched by stage because the two
videos differ in length, and the last execution frame is the end of the rollout.}
\label{fig:qual}
\vspace{-0.2in}
\end{figure*}

\subsection{Setup}
\label{sec:exp-setup}

\paragraph{Benchmark.}
On RoboTwin~2.0~\citep{robotwin2}, a bimanual simulation benchmark, we follow the split of
Zero-WAM~\citep{zerowam}. Seven tasks are held out and never used for training, namely place object on scale,
stamp seal, open microwave, move stapler to pad, place bread in basket, place empty cup and stack blocks three.

\paragraph{Compared references.}
We compare two kinds of reference for the same WAM. \emph{Human video} is the setting of
Zero-WAM, in which every episode of a task is given the human demonstration video that Zero-WAM's evaluation
protocol assigns to that task. \emph{Twin video} is our \method, in which every episode is given the twin video that a
coding agent produced from that episode's own sensor package and instruction. Each kind of reference is tested with
a model fine-tuned on that kind. The two models start from the same checkpoint and see the same robot episodes for
the same number of steps, so they differ only in the reference attached to each episode.

\paragraph{Fine-tuning.}
We start from the pre-trained Zero-WAM checkpoint and fine-tune it on robot episodes that are each paired with a
reference video, with language disabled. The RoboTwin data are 4{,}109 scripted-expert episodes of 42 training
tasks. For the twin model each episode is paired with its hindsight twin video, and for the human model with a
human video of the same task from the Zero-WAM release. Each model is trained for 16{,}080 steps on two NVIDIA
RTX PRO 6000 Blackwell GPUs, which takes about 16 hours. Appendix~\ref{app:eval}
describes the data and shows the training curves.

\paragraph{Imagination.}
The agent works from the sensor package, the instruction and the toolkit. It may run its program in the twin at
most $B = 10$ times, and every run is followed by $K = 6$ replays with displaced objects. The agent is Claude Opus~5.5, used off the shelf in the Claude Code harness. On RoboTwin, a twin video is produced once
per test episode, before the robot moves, and is reused for all its repetitions. On the real robot, every trial has
its own twin video (\cref{sec:exp-real}).

\paragraph{Protocol.}
On RoboTwin we use 20 seeds of each held-out task that the benchmark's scripted expert can solve and
run every seed 10 times with each kind of reference, each time with new sampling noise in the model. This gives
200 episodes per task and 1{,}400 per condition. Both conditions run on the same seeds and use the last checkpoint
of their run and a reference guidance scale of $w = 5$.

\subsection{Main Results}
\label{sec:exp-robotwin}

\Cref{tab:robotwin} gives the result. Its last two columns are the controlled comparison, in which the model, the
robot episodes and the number of training steps are the same and only the kind of reference differs. The first
three columns repeat the numbers that Zero-WAM reports for itself and for two language-conditioned baselines.

\method reaches the highest average success rate in \cref{tab:robotwin}, and the controlled comparison shows that
the twin video is the better reference. Replacing human videos with twin videos raises the average success rate
from 54.6\% to 61.6\% and improves five of the seven tasks. Among these five, the gain is largest where the human
video helps least. Place object on scale and open microwave are the hardest of the five with a human video (39.0\%
and 37.5\%), and there the twin video adds 20.0 and 13.0 points. The two remaining tasks lie at the extremes. Place
empty cup is the easiest task with a human video (92.5\%) and the only one on which the human video stays ahead
(84.5\% with a twin video). Stack blocks three stays below 10\% for every model in the table, which points to a
limit of the WAM rather than of the reference.

\begin{figure*}[t]
\centering
\includegraphics[width=\textwidth]{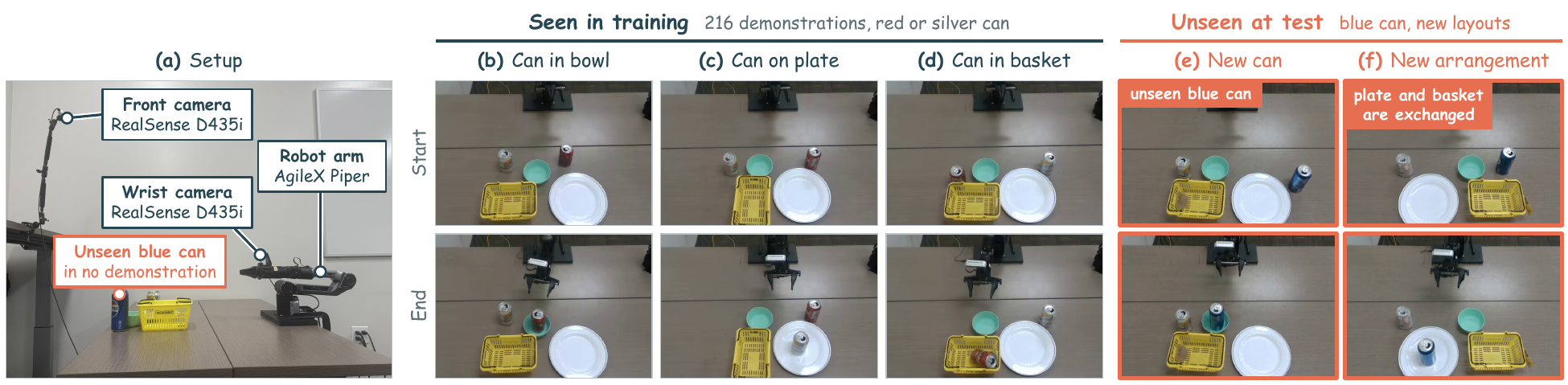}
\caption{Real-robot setup and tasks. (a) The AgileX Piper arm with its front and wrist cameras and the unseen
blue can. (b--d) Seen in training. Start and end of one teleoperated demonstration per target, each with a red or
a silver can. (e, f) Unseen at test. The blue can is taller than the training cans and occurs in no
demonstration. In (f) the plate and the basket are also exchanged, an arrangement that occurs in no
demonstration.}
\label{fig:real-setup}
\vspace{-0.2in}
\end{figure*}

\subsection{What the Model Takes from the Reference}
\label{sec:exp-analysis}

\paragraph{The rollout follows its twin video.}
\Cref{fig:qual} shows twin videos above the rollouts they guide, and in both examples the rollout does what its
twin video shows. The robot grasps the same object, carries it to the same target and passes through the same
stages in the same order, from reaching and grasping to transport and placement. Since language is disabled, the
twin video is the model's only source for which object to move and where to put it, so this agreement comes from
the reference. The agreement holds although a twin video is only a coarse picture of the scene. It shows the
stapler as a blue box and the grainy coaster as a plain disc, without textures or shadows. The model thus takes the course
of the task from its reference and the look of the scene from its own camera, which is why a twin of plain shapes
suffices.

\paragraph{The twin-trained model depends on its reference.}
A model can profit from a better reference only if its actions depend on the reference. We measure this dependence
by exchanging the reference for a wrong one. On 70 held-out demonstrations of the seven unseen RoboTwin tasks, we
compute the action loss of each model once with the episode's own reference and once with the reference of a
different task (\cref{tab:swap}). For the model trained on twin videos, the wrong reference raises the loss by 18\%,
and the own reference gives the lower loss in 53 of the 70 episodes. For the model trained on human videos, the
loss rises by only 1.5\%, and the own reference gives the lower loss in 40 of the 70 episodes, close to chance. The
model trained on human videos is thus nearly indifferent to which video it is given, whereas the model trained on
twin videos relies on its reference to choose its actions. We attribute this difference to how well the reference
matches the robot's own view. A human video shows another embodiment in another scene, which leaves the model
little to align its actions with. A twin video shows the robot itself in its own scene and from its own camera, so
the motion in the video maps directly onto the actions to take. A reference made for the robot's own situation is
therefore one that the model learns to use.

\begin{table}[!ht]
\caption{Action loss ($\times 10^{-3}$) on 70 held-out RoboTwin demonstrations, with the episode's own reference
and with the reference of a different task. The last column counts the episodes in which the own reference gives
the lower loss.}
\label{tab:swap}
\centering
\small
\begin{tabular}{@{}lcccc@{}}
\toprule
Trained on & Own & Exchanged & Increase & Own lower \\
\midrule
Human videos & 5.40 & 5.48 & 1.5\% & 40 of 70 \\
Twin videos  & 4.64 & 5.47 & 18.0\% & 53 of 70 \\
\bottomrule
\end{tabular}
\end{table}

\begin{figure*}[t]
\centering
\includegraphics[width=\textwidth]{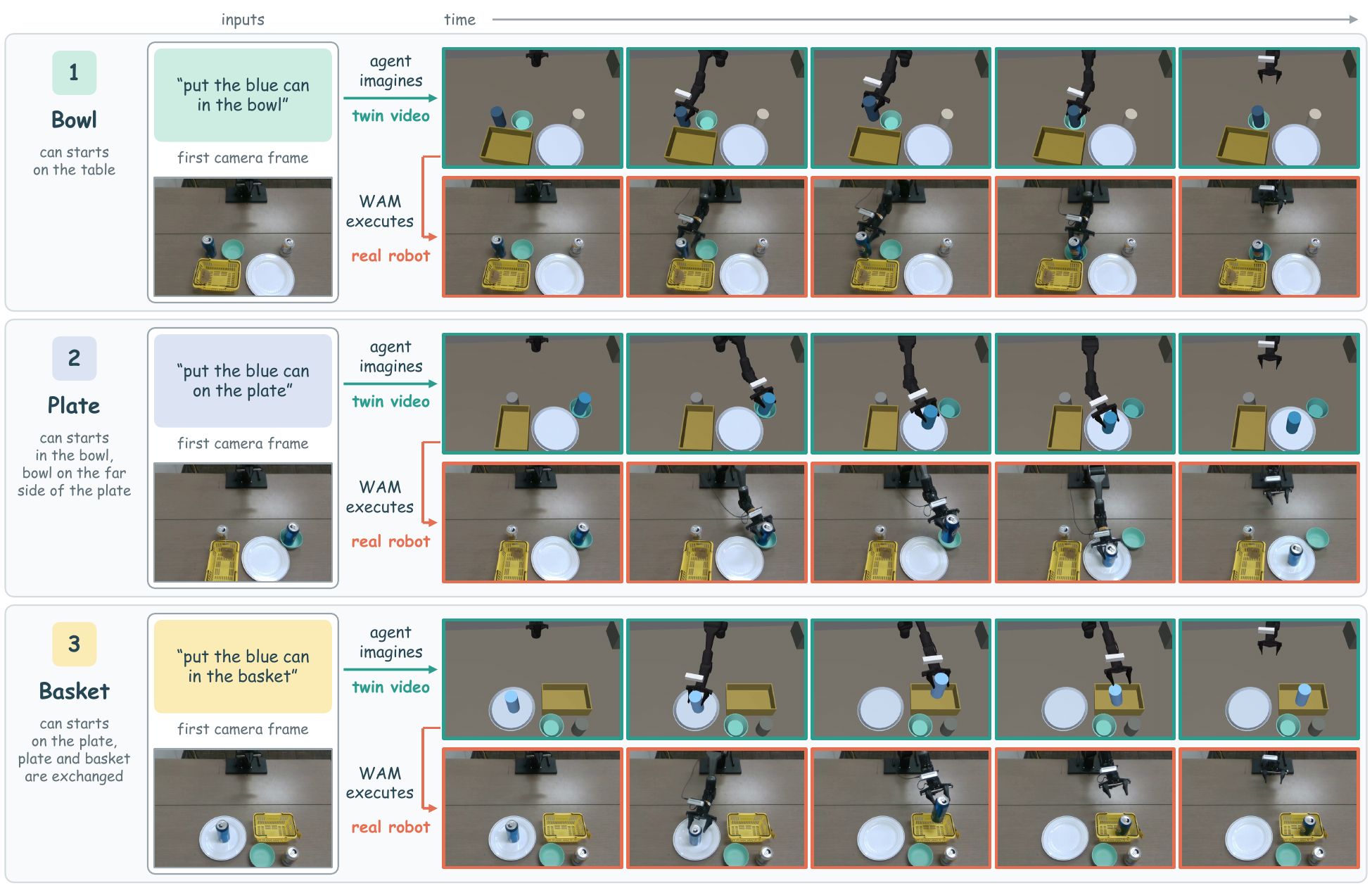}
\caption{Real-robot trials of \method, one per target. From the instruction and the first camera frame the agent
writes the twin video (green frames), and the WAM follows this video on the robot (orange frames). The five frames
of a row are matched by stage. The blue can occurs in no demonstration. Two of the container arrangements also
occur in no demonstration, the bowl on the far side of the plate in the second trial and the exchanged plate and
basket in the third.}
\label{fig:real}
\vspace{-0.2in}
\end{figure*}

\paragraph{Hindsight twin videos suffice for training.}
The model is trained on hindsight twin videos, which replay demonstrations, but it is tested on twin videos that an
agent writes (\cref{sec:pairs}). An agent's plan can differ from a demonstration in speed, grasp and order, so this
mismatch could cost success at test time. To measure the cost, we remove the mismatch and give the model a
reference of the training kind at test time, namely the scripted expert's solution of the test scene replayed in
its twin. This reference needs the expert, so it serves only as a diagnostic and is not available to \method. It
brings no gain over the agent's twin video (40 against 41 successes of 70 episodes, \cref{tab:refs}). Agent plans
also end by returning the arms to their start pose, and cutting this final segment from the reference does not
help either (37 of 70). The model thus follows a twin video written by an agent as well as a reference of the kind
it was trained on. Training pairs can therefore be made from demonstrations alone, with no agent in the loop.

\begin{table}[!ht]
\caption{Reference given to the twin-trained model at test time. Successes out of 70 episodes (7 tasks, 10 seeds,
one episode each).}
\label{tab:refs}
\centering
\small
\begin{tabular}{@{}lc@{}}
\toprule
Test reference & Success \\
\midrule
Twin video of the agent (ours)       & 41 \\
Replay of the scripted expert        & 40 \\
Agent video without the return home  & 37 \\
\bottomrule
\end{tabular}
\end{table}

\paragraph{Cost of imagination.}
A twin video takes the agent only minutes to produce. We measure this cost on 35 new RoboTwin episodes, 5 seeds for
each of the seven unseen tasks, with the agent at low reasoning effort. A video took a median of 1.7 minutes from the camera image to the finished video, runs in the
twin included, and the longest took 6.2 minutes. The agent generated a median of 2{,}800 tokens per video. In 23
of the 35 episodes a single run in the twin was enough, and no episode used more than 7 of the $B = 10$ runs.
Open microwave is the most expensive task, with a median of 4 runs and 2.9 minutes (\cref{tab:cost}). We compared
the 35 videos with the camera images. 34 showed the instructed task on the first attempt, and the
remaining one after it was regenerated (Appendix~\ref{app:eval}).

\subsection{Real Robot}
\label{sec:exp-real}

\paragraph{Setup.}
We use a single AgileX Piper arm with six joints and a parallel gripper, observed by a front and a wrist camera
(\cref{fig:real-setup}a). To adapt \method to this arm, we fine-tune its WAM on 216 teleoperated demonstrations paired
with their hindsight twin videos. Each demonstration places a red or a silver can in a bowl, on a plate or in a
basket (\cref{fig:real-setup}b--d). The imagination stage is the one used in simulation, with the same agent and
the same budget. Only color images are used, and the depth image is estimated from the front-camera frame
(Appendix~\ref{app:real}).

\paragraph{Unseen object and layouts.}
The test departs from the demonstrations in two ways (\cref{fig:real-setup}e,\,f). The can is blue and taller than
the training cans and occurs in no demonstration. The layout is also new in every trial. The operator sets up the
table by hand and moves the blue can each time, so that it starts on the table, on the plate or in the bowl. In
some trials the containers are also arranged in a way that occurs in no demonstration. The table always holds all
three containers and one of the training cans, and the instruction names the blue can and one container. For every
trial a new agent writes the twin video from the first front-camera frame. The model receives no instruction, so
the can to move and the container to put it in reach the model only through the twin video. A trial succeeds if
the blue can rests in or on the instructed container at the end.

\begin{table}[!ht]
\caption{Real-robot trials with a blue can that occurs in no demonstration. Demos counts the training
demonstrations with this target, all with a red or a silver can. Agent time is the median over the trials and
robot motion time the median over the successful trials, each with its range.}
\label{tab:real}
\centering
\small
\setlength{\tabcolsep}{5pt}%
\begin{tabular}{@{}lcccc@{}}
\toprule
Target & Demos & Success & Agent time (s) & Motion time (s) \\
\midrule
Bowl   & 80 & 9/10 & 66 (59--79) & 11.6 (10.0--14.0) \\
Plate  & 56 & 8/10 & 72 (62--102) & 11.6 (10.8--13.2) \\
Basket & 80 & 7/10 & 95 (74--176) & 11.6 (10.8--14.0) \\
\midrule
Total  & 216 & 24/30 & 75 (59--176) & 11.6 (10.0--14.0) \\
\bottomrule
\end{tabular}
\vspace{-0.2in}
\end{table}

\paragraph{Results.}
\method generalizes to the unseen can in new layouts. The blue can ends in the instructed container in 24 of 30
trials, 9 of 10 for the bowl, 8 of 10 for the plate and 7 of 10 for the basket (\cref{tab:real}). In no trial does
the robot pick up the training can or take the blue can to another container, although they are on the table every
time. The twin video alone thus tells the model reliably which object to move and where to put it. The model has
seen no demonstration of the blue can. The agent places the can in the twin from the camera frame, and the model
grasps the real can by following the twin video. The new object thus required no new demonstration.
\Cref{fig:real} shows one trial per target, in which the rollout follows its twin video stage by stage, as in
simulation. The cost also stays low on the real robot. The agent writes a twin video in a median of 75 seconds,
and a successful rollout takes a median of 11.6 seconds of robot motion.

\section{Conclusion}
\label{sec:conclusion}

We presented \method, a \ctwa pipeline in which a coding agent imagines a task in code and a WAM acts in the world.
The agent writes the task as a program, tests the program in a physics twin of the scene until its success checks
pass, and renders the accepted run as a twin video, which the WAM follows in closed loop. The reference of the WAM
is thereby made for the robot's own situation. It shows the robot itself in its current scene, its motion has been
tested for feasibility, and it requires neither a human demonstrator nor a video generation model. On seven unseen
RoboTwin~2.0 tasks, twin videos are better references than human videos, raising the average success rate from
54.6\% to 61.6\%, and the WAM trained on twin videos relies far more on its reference.
On a real robot arm, \method generalizes to an unseen object in new layouts, succeeding in 24 of 30 trials. These
results suggest that reasoning in code and verification in simulation can be added to a WAM at test time through
its reference video, which guides the WAM better than a human video and lets it handle new objects and layouts
without new demonstrations.

\paragraph{Limitations and future work.}
First, the twin represents a scene with simple primitives in a rigid-body simulation. This covers rigid and
articulated objects, whereas deformable objects and liquids require a richer simulation. Second, the agent imagines
once, before the robot moves, and the twin video stays fixed during execution. Imagining again when the scene
departs from the twin video would let the reference follow such changes. Third, the WAM is fine-tuned for each
robot on demonstrations paired with their hindsight twin videos. Pre-training a WAM on twin videos across robots
could remove this step. The agent and the WAM are separate modules, so each can be exchanged for
a stronger one as coding agents and WAMs improve.

\bibliography{refs}
\bibliographystyle{icml2026}

\newpage
\appendix
\onecolumn
\section{Details of the Imagination Stage}
\label{app:imagine}

This appendix gives the details of the toolkit \kit that \cref{sec:imagine} summarizes.

\paragraph{Twin construction.}
Perception uses the head RGB-D image only. Depth pixels are back-projected to the robot base frame with $K$ and
$T_{wc}$. The table is the dominant horizontal plane, found from the height histogram and refined by RANSAC. The
robot is removed by rendering $\mathcal{M}$ at $q_0$ from the calibrated camera and masking its pixels. The remaining
points above the table are segmented by depth edges and connected components, and each segment is fitted with one
primitive, which is a box, a cylinder, a bowl (hollow round) or a plate. Flat items such as mats are found from
their color contrast with the table. Each object $o_k$ is stored with its type, bottom-center position, yaw, size
and median color. The twin
\begin{equation}
  \twin = \big(\mathcal{M},\ \text{table},\ \{o_k\}_{k=1}^{n},\ \text{cameras}\big)
\end{equation}
is a MuJoCo model~\citep{mujoco} of the robot, the table, the primitives, and virtual cameras placed at the
calibrated poses of the real ones. Perception also writes the head image with every object outlined and numbered,
and a text list of the objects, which is what the agent reads. The twin has no textures.

\paragraph{The task program.}
\textsc{edit} grounds the instruction and repairs the twin. The agent selects the objects that $\ell$ refers to by
their properties (type, color, size, spatial relations), and corrects perception where the annotated image
disagrees with the fitted primitives. It can merge segments of one object and refit them to the depth points, change
a primitive's type, mark objects as static, and add parts that a single primitive cannot express, such as handles,
hollow containers, and hinged or sliding joints for doors and drawers. Sizes and shapes may be changed only to match
the depth data, never to make a skill succeed.

\textsc{plan} is a sequence of skill calls, which include \texttt{pick}, \texttt{place}, \texttt{move\_to},
\texttt{press}, \texttt{arc} (rotation about an axis, for doors and lids) and two-arm lifts. Each skill solves
inverse kinematics on $\mathcal{M}$, enumerates candidates (for a pick these are top-down, tilted, side and rim
grasps), rejects those whose motion would collide with the table, the other arm or other objects, and then executes
the chosen waypoints in physics. Objects are never attached to the gripper and move only through
contact.

\textsc{check} states the success predicates on the final twin state, for example that one object rests on or
inside another, lies within a tolerance of a position, has a given yaw, that a joint has moved, and that all objects
are at rest and released. A check that no unplanned robot contact occurred is added automatically.

\paragraph{Runner and verification.}
The runner builds $\twin' = \textsc{edit}(\twin)$, executes \textsc{plan}, evaluates \textsc{check}, and returns a
structured result. It contains the outcome of each check with its measured value, the first error if a skill failed
(for example the closest obstacle, or an unreachable pose), and a log of the chosen grasps and clearances. The
runner then replays the plan $K$ times with every movable object displaced by a random planar offset and rotation
$\delta_k$ (standard deviations of 5\,mm and $3^\circ$). A run is also rejected if the arm passes through itself at
any time. The feedback the agent acts on is measured, not judged from images. The agent reads numbers such as a
final position error or a named colliding pair, and looks at rendered keyframes only when those do not explain a
failure. If the toolkit lacks a capability, the agent may patch a private copy for the episode.

\paragraph{Rendering.}
The accepted rollout is rendered at 20\,Hz from the virtual head camera before it is resampled to $T_r = 61$ frames.

\section{Evaluation Details}
\label{app:eval}

\paragraph{Fine-tuning data.}
The 42 RoboTwin training tasks are the tasks of the benchmark without the seven held-out ones and without put
bottles dustbin. The released demonstrations of this task use a different robot, so we built no twins for it. Of the 4{,}109 episodes, 2{,}009 are released demonstrations whose
hindsight twin passed our replay check, and 2{,}100 were collected anew with the benchmark's scripted expert
(50 per task). The first half of training uses the 2{,}009 released episodes and the second half all 4{,}109. The
human model follows the same schedule on the same episodes. A released episode keeps the human video that the release pairs with it, and a new
episode gets a random human video of its task.

\begin{figure}[!ht]
\centering
\includegraphics[width=\textwidth]{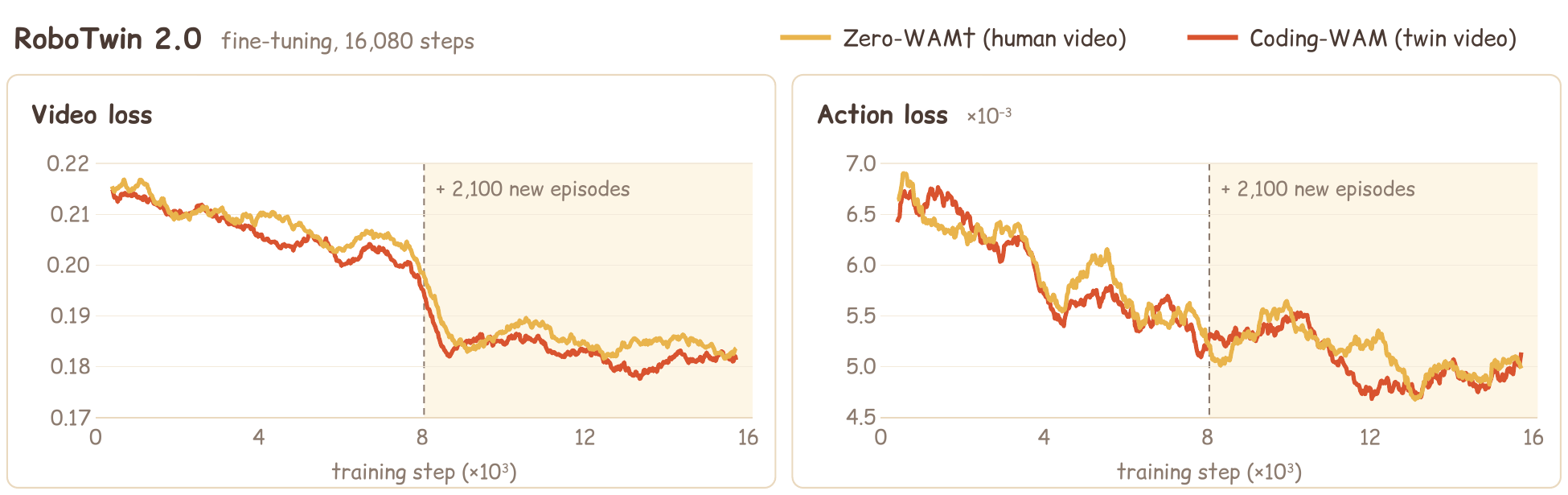}
\caption{Training losses of the two RoboTwin models, which are fine-tuned on the same robot episodes,
Zero-WAM$^{\dagger}$ with human videos and \method with twin videos. Each curve is a moving average over 800 steps
of the loss logged at every training step. In the shaded half, the 2{,}100 new episodes are part of the training
data.}
\label{fig:train-robotwin}
\end{figure}

\paragraph{Training curves.}
The losses of both RoboTwin models fall throughout training, and the two models follow nearly the same curves
(\cref{fig:train-robotwin}). Over the last 1{,}000 steps, the mean action loss is $5.06 \times 10^{-3}$ for the
twin model and $5.00 \times 10^{-3}$ for the human model, and the mean video loss is 0.182 and 0.183. The two
models thus fit their training episodes equally well. The drop of the video loss at step 8{,}040 coincides with
the 2{,}100 new episodes entering the training data.

\paragraph{Reference videos.}
A twin video always has 61 frames. The human videos are used as released, with 61 frames for five tasks and 73
frames for open microwave and stack blocks three. The human condition has one video per task, and the twin
condition one video per seed.

\paragraph{Cost measurement.}
The 35 episodes of the cost measurement in \cref{sec:exp-analysis} use 5 seeds per task that appear in no other
experiment of this paper, and their videos are not evaluated with the executor. Time is the wall-clock time from
the start of the agent session to its final answer and includes the runs in the twin. Tokens are those generated
by the agent. \cref{tab:cost} gives the cost per task. The first video of one episode of place bread in
basket moved only one of the two breads. It was regenerated, and the new video is correct. \cref{tab:cost}
counts the new session.

\begin{table}[h]
\caption{Cost of a twin video on 5 new episodes per task. Runs counts the runs in the twin out of the budget of
$B = 10$.}
\label{tab:cost}
\centering
\small
\begin{tabular}{@{}lcccc@{}}
\toprule
Task & Runs (median) & Runs (max) & Minutes (median) & Tokens (median) \\
\midrule
Place object on scale  & 1 & 5 & 1.0 & 2{,}700 \\
Stamp seal             & 1 & 3 & 1.2 & 2{,}800 \\
Open microwave         & 4 & 7 & 2.9 & 10{,}400 \\
Move stapler to pad    & 1 & 1 & 1.0 & 2{,}400 \\
Place bread in basket  & 2 & 7 & 2.0 & 4{,}000 \\
Place empty cup        & 1 & 1 & 2.6 & 2{,}500 \\
Stack blocks three     & 1 & 1 & 2.8 & 2{,}500 \\
\midrule
All 35 episodes        & 1 & 7 & 1.7 & 2{,}800 \\
\bottomrule
\end{tabular}
\end{table}

\section{Real-Robot Details}
\label{app:real}

\begin{figure}[!ht]
\centering
\includegraphics[width=\textwidth]{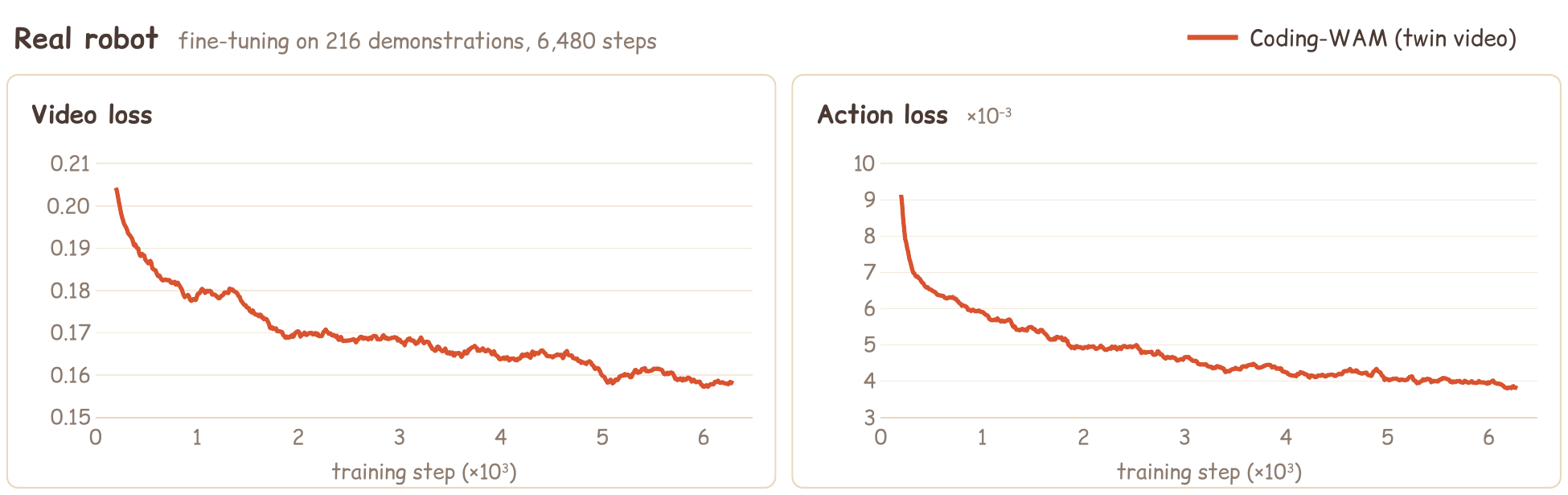}
\caption{Training losses of the real-robot model. Each curve is a moving average over 400 steps of the loss
logged at every training step.}
\label{fig:train-real}
\end{figure}

\paragraph{Robot and data.}
The robot is a single AgileX Piper arm with six joints and a parallel gripper, a fixed front camera and a wrist
camera. Both cameras are Intel RealSense D435i, of which only the color image is used. An action sets absolute
targets for the six joints and the gripper opening. The 216 demonstrations were recorded by teleoperation at 30\,Hz. In each of them the arm places one can,
red or silver, in a bowl, on a plate or in a basket, and ends in a raised pose in front of the table. Every
demonstration is paired with its hindsight twin video (\cref{sec:pairs}). Fine-tuning starts from the pre-trained
Zero-WAM checkpoint and runs for 6{,}480 steps with language disabled. Both losses fall throughout training
(\cref{fig:train-real}), and the mean action loss falls from $7.4 \times 10^{-3}$ over the first 1{,}000 steps to
$3.9 \times 10^{-3}$ over the last 1{,}000.

\paragraph{Twin from one RGB frame.}
The demonstrations contain no depth images. For the demonstrations and the test trials alike, the depth image of
the sensor package is estimated from the front RGB frame by a monocular depth model and aligned to the table plane
with the camera calibration. Perception models a can with the nominal size of its type, which is 6.6\,cm wide and
12.2\,cm tall for the training cans and 15.7\,cm tall for the blue can.

\paragraph{Imagination.}
Every trial starts a new session of the agent of \cref{sec:exp-setup}, with the same budget of $B = 10$ runs and
$K = 6$ replays. The agent receives the sensor package, the instruction, the toolkit and a one-page guide to this
robot cell with a starter program and five example programs for the demonstration tasks. Two settings match the
twin to the demonstrations. The joints of the twin arm are limited to the range that the demonstrations cover, and
after a placement the twin arm moves to the raised pose in which the demonstrations end. The twin video is
resampled to $T_r = 61$ frames, as in training.

\paragraph{Execution.}
The model uses 10 denoising steps for the video and 20 for the actions, with a reference guidance scale of
$w = 5$. %
The first inference of a trial returns 12 action steps at 30\,Hz and every later one 24. All of them are executed before the next inference, as
in the evaluation client released with Zero-WAM, and the arm holds its pose while the model computes. One
inference takes a median of 2.2\,s on one NVIDIA RTX PRO 6000 GPU. Before the
six joint targets are sent to the arm, they are smoothed by a quadratic fit over a sliding window of 9 steps.

\paragraph{Protocol.}
The table holds the bowl, the plate, the basket, the blue can and one training can. The operator sets up the
table by hand before every trial, and no layout is copied from a demonstration. The blue can is moved every time
and starts on the table, on the plate or in the bowl. In the demonstrations the bowl and the basket always stand
on one side of the plate. In some trials the containers are arranged as in no demonstration, with the bowl on the
far side of the plate or with the plate and the basket exchanged. The instruction asks to put the blue can in the
bowl, on the plate or in the basket. The operator
stops the robot and judges the final state.

\end{document}